\documentclass[lettersize,journal]{IEEEtran}
\usepackage{amsmath,amsfonts}
\usepackage{algorithmic}
\usepackage{algorithm}
\usepackage{array}
\usepackage[caption=false,font=normalsize,labelfont=sf,textfont=sf]{subfig}
\usepackage{textcomp}
\usepackage{stfloats}
\usepackage{url}
\usepackage{verbatim}
\usepackage{graphicx}
\usepackage{cite}
\usepackage{booktabs} 
\usepackage{xcolor}

\usepackage{multirow}

\begin{document}

\title{Autonomous Blood Suction in Robot-Assisted Minimally Invasive Surgery via a Continuum Robot}

 \author{Chang Zhou, Zhefeng Huang, Mohammad Hajiha, Brendan M. Browne, and Yue Chen,~\IEEEmembership{Member,~IEEE}
\thanks{ Corresponding author: Yue Chen}
\thanks{Chang Zhou and Zhefeng Huang are with The Department of Mechanical Engineering, Georgia Institute of Technology, Atlanta, GA
30332 USA (e-mail: czhou368@gatech.edu, zhuang480@gatech.edu).}
\thanks{Mohammad Hajiha and Brendan M. Browne are with The Department of Urology and Urology Research, Innovation, and Technology Center (URITeC), Emory University School of Medicine, Atlanta, GA 30307
USA (e-mail: mohammad.hajiha@emory.edu, brendan.michael.browne@emory.edu).}
\thanks{Yue Chen is with The Wallace H. Coulter Department of Biomedical Engineering, Georgia Institute of Technology and Urology Research, Innovation, and Technology Center (URITeC), Emory University, Atlanta, GA 30332
USA (e-mail: yue.chen@bme.gatech.edu).}
\thanks{Manuscript received XXXX XX, XXXX; revised XXXX XX, XXXX.}}



\maketitle

\begin{abstract}
Effective suction during robot-assisted minimally invasive surgery
(RAMIS) requires frequent manual positioning of the suction tube near the
operative site, a process that relies heavily on bedside assistance and repeated coordination that can interrupt the workflow. 
This paper presents a continuum suction robot (CSR) that autonomously follows a surgeon-controlled instrument to provide suction near the operative sites. A vision-based framework combines a lightweight tip estimation network (TEN) with stereo disparity to estimate the CSR tip position in 3D. 
An online Jacobian estimation method is used for closed-loop control, with a piecewise constant curvature (PCC)
model incorporated as a physical prior. The CSR prototype 
is integrated with the da Vinci Research Kit (dVRK) to establish feasibility. Experiments evaluated 3D
tip estimation, target reaching, path following, and autonomous suction.
The 3D tip estimation achieved a mean error of $1.22~\mathrm{mm}$ at
approximately $19~\mathrm{Hz}$. 
Target reaching achieved a 100\% success rate with a reaching error of $1.20~\mathrm{mm}$, while path following achieved a mean
error as low as $1.40~\mathrm{mm}$. A bleeding-mimicking phantom was
developed with fluid emerging from within the phantom at predefined
sites. Autonomous suction achieved fluid removal ratios of $93.5\%$ and
$92.7\%$ for static and dynamic tool following, respectively, with
average target-reaching times within $10~\mathrm{s}$.  These results demonstrate the potential of the CSR to enable autonomous suction assistance in RAMIS, advancing toward reduced bedside workload and greater autonomy in robotic surgery. 
\end{abstract}

\begin{IEEEkeywords}
Continuum suction robots, 3D tracking, closed-loop control.
\end{IEEEkeywords}

\section{Introduction}

Robot-assisted minimally invasive surgery (RAMIS) has transformed modern surgical practice by providing enhanced dexterity, tremor suppression, and ergonomic manipulation~\cite{lanfranco2004robotic,moustris2011evolution}. Among the available robotic platforms, the da Vinci Surgical System has become the most widely adopted system for a broad range of procedures~\cite{diana2015robotic}. Despite these technological advances, successful robotic surgery depends heavily on maintaining a clear endoscopic view of the operative field. However,  bleeding is frequently encountered during tissue dissection and vessel manipulation and can rapidly obscure critical anatomical structures, compromise surgical visibility, and interrupt the surgical workflow~\cite{hashizume2004robotic}. Consequently, timely blood evacuation is essential for maintaining visualization and ensuring safe and efficient surgical manipulation. 

However, unlike the surgeon's robotic tools, blood suction in current robotic surgery remains predominantly a manual task performed by a bedside assistant, creating a critical bottleneck in an otherwise highly robotized surgical workflow. The bedside assistant plays a critical role in maintaining visualization by continuously coordinating with the surgeon, responding to verbal instructions, anticipating surgical intent, and safely maneuvering the suction tool within the constrained operative workspace~\cite{yuh2013bedside,brian2024consensus}. During robot-assisted surgical procedures, the console surgeon communicates the desired suction location to the bedside assistant through verbal instructions and nonverbal cues, including robotic tool movements~\cite{raheem2018variability,wong2023workflow}. The bedside assistant subsequently advances the suction instrument toward the indicated region to remove accumulated blood or fluid and maintain a clear operative field.
This collaborative workflow requires constant communication, precise coordination, and considerable technical experience, making suction performance highly dependent on the skill of the bedside assistant~\cite{britton2022role,hazen2023effect}. Furthermore, the crowded environment around the assistant port and robotic arms increases the risk of tool interference, limiting the efficiency and consistency of manual suction assistance~\cite{wong2023improving}. Consequently, developing a robotic suction assistant capable of following the surgeon's intent while safely operating alongside the robotic tools has the potential to substantially improve the surgical workflow.

Recent advances in robotic suction have explored different approaches to reducing the workload of the bedside assistant. Commercial systems such as the Remotely Operated Suction Irrigation (ROSI)~\cite{martinez2021impact} enable the console surgeon to directly manipulate a flexible suction catheter, 
eliminating the need for a dedicated assistant during suction while preserving full surgeon control. Clinical studies have demonstrated the feasibility and safety of using ROSI in robotic procedures~\cite{martinez2021impact,barragan2022neurotechnological}. However, it still requires a robotic surgical tool to grasp and manipulate the suction catheter, thereby occupying one of the available surgical tools during suction. In parallel, researchers have also investigated autonomous robotic blood suction to reduce the workload of both the bedside assistant and the surgeon. Early efforts focused on image-based perception and model-based control. Richter \textit{et al.} developed an autonomous robotic suction system that detects blood flow from endoscopic images and actively removes blood to maintain a clear surgical field~\cite{richter2021autonomous}, while Huang \textit{et al.} formulated blood suction as a model-predictive control problem using differentiable fluid simulations to optimize suction trajectories for hemostasis~\cite{huang2021model}. Lai \textit{et al.} investigated autonomous blood suction using a soft continuum robot with verticalized-tip trajectory tracking, demonstrating the feasibility of robotic suction using compliant manipulators~\cite{lai2021verticalized}. More recently, learning-based methods have gained increasing attention. Ou \textit{et al.} proposed a sim-to-real reinforcement learning framework for autonomous blood suction \cite{ou2024autonomous}, which was later extended to integrated irrigation and suction on the da Vinci Research Kit (dVRK)~\cite{ou2025learning}. Beyond low-level motion control, Zargarzadeh~\textit{et al.} incorporated multimodal large language models for high-level decision-making in robot-assisted blood suction~\cite{zargarzadeh2025decision}. Semi-autonomous shared-control paradigms have also been investigated, such as the SACHETS framework, which combines autonomous assistance with teleoperation during emergency suction tasks~\cite{barragan2021sachets}. 


Despite these advances, many autonomous suction approaches focus on identifying suction targets from the observed blood distribution and executing suction independently of the surgeon's ongoing tool manipulation. However, in clinical robot-assisted surgery, suction is often a collaborative task in which the console surgeon communicates the desired suction location, and the bedside assistant positions the suction instrument accordingly. This clinical workflow motivates an alternative approach in which the surgeon retains control over the surgical objective while the suction robot autonomously performs the repetitive positioning task. Rather than explicitly detecting bleeding or inferring when suction is required, the surgeon-controlled surgical tool can serve as an implicit spatial reference for suction assistance. By continuously tracking and following the surgical tool, the suction robot can maintain its tip near the operative region without requiring continuous manual positioning. Such an approach has the potential to reduce the bedside assistant's workload while preserving the surgeon's ability to guide suction positioning through surgical tool motion.
In this work, we present a continuum suction robot (CSR) assistant
for RAMIS that integrates a continuum robotic
platform, real-time vision-based perception, and closed-loop motion
control. The main contributions of this work are threefold:
\begin{itemize}

    \item A CSR is developed to provide flexible suction assistance
    in RAMIS. The CSR can be introduced
    through an assistant port and supports both joystick-based manual
    operation and autonomous suction assistance.

    \item A real-time vision-based perception framework is developed for
    3D positional tracking of the CSR tip and surgical tools from stereo endoscopic
    images.

    \item A closed-loop control framework is developed for autonomous
    surgical-tool following without requiring an accurate CSR kinematic
    model, enabling autonomous positioning of
    the CSR relative to the surgeon-controlled left tool.

\end{itemize}
The remainder of this paper is organized as follows. Section~II presents
the design and fabrication of the proposed CSR hardware. Section~III describes the vision-based perception framework and the closed-loop control framework. Section~IV describes the experimental setup and
presents the experimental validation of the proposed system. Finally,
Section~V concludes the paper.

\section{Hardware}

\begin{figure*}
    \centering
    \includegraphics[width=\linewidth]{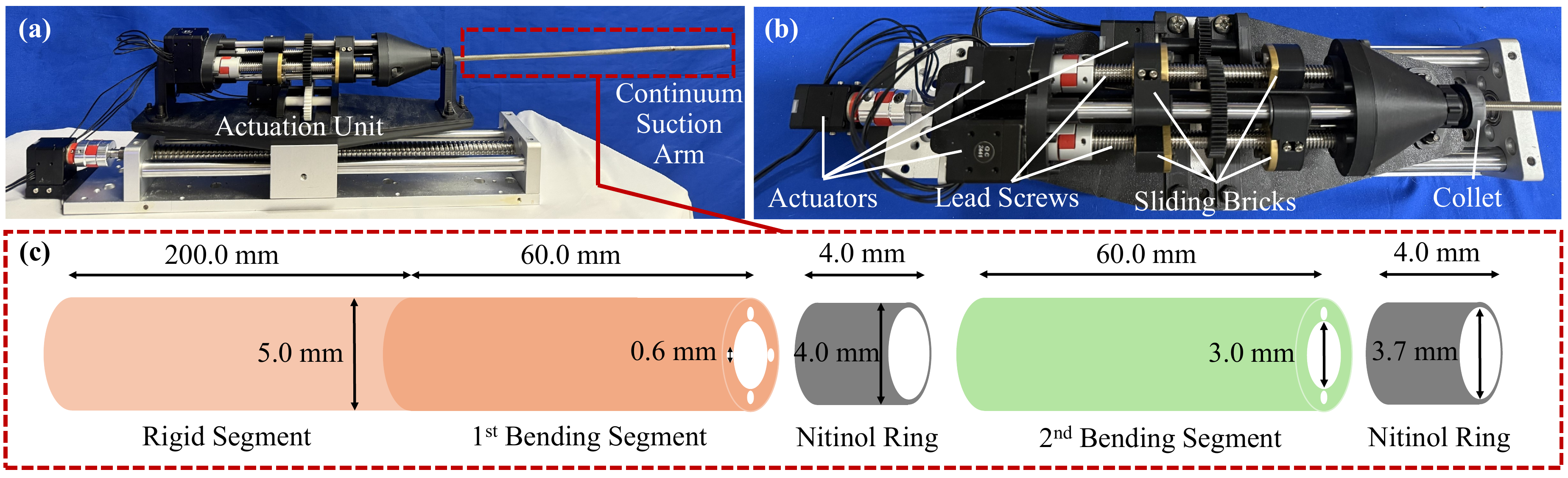}
    \caption{(a) The proposed continuum suction robot prototype. (b) The actuation unit. (c) The schematic of the continuum suction arm structure.}
    \label{fig:hardware}
\end{figure*}

\subsection{System Overview}

The proposed CSR is designed to operate alongside the dVRK, with the stereo endoscope providing visual feedback for perception and closed-loop control. The CSR, illustrated in Fig.~\ref{fig:hardware}, mainly comprises a continuum suction arm and an actuation unit mounted onto a linear stage. The continuum suction arm consists of a rigid segment and two bending segments, providing two bending degrees of freedom (DoFs). 
The actuation unit and the linear stage provide the rotational DoF and insertion DoF, respectively.

\subsection{Continuum Suction Arm Design}

As shown in Fig.~\ref{fig:hardware}(a), the continuum suction arm has a total length of $L=328.0$~mm and incorporates two bending segments with orthogonal bending planes, enabling non-planar deformation of the arm and enhanced distal dexterity. As illustrated in Fig.~\ref{fig:hardware}(c), the arm consists of a 200-mm rigid segment, a 60-mm first bending segment, a 4-mm Nitinol coupling ring, a 60-mm second bending segment, and a 4-mm distal Nitinol ring. In this work, the \emph{backbone} refers to the imaginary central axis of the continuum arm.

The rigid segment and the first bending segment are fabricated as a continuous five-lumen tube with an outer diameter (OD) of 5.0~mm. The tube consists of one large central lumen with a 3-mm inner diameter (ID) for accommodating the suction tube and four satellite lumens with 0.6-mm IDs for routing the actuation tendons. A continuous silicone tube with an OD of 3.0~mm and an ID of 2.0~mm passes through the central lumen along the entire length of the continuum arm and serves as the suction channel. Although fabricated as a continuous tube, the two sections employ Pebax materials with different durometers. The higher-durometer Pebax (72D) in the 200-mm proximal section provides structural rigidity for transmitting insertion and axial rotation, whereas the lower-durometer Pebax (35D) in the subsequent 60-mm section provides the compliance required for tendon-driven bending.

The second bending segment is a 60-mm-long, three-lumen tube with the same OD of 5.0~mm. It is fabricated from the same Pebax material as the first bending segment and consists of a central lumen for accommodating the continuous silicone suction tube and two satellite lumens for routing the distal tendon pair. A 4-mm-long Nitinol ring with an OD of 4.0~mm and an ID of 3.7~mm connects the two bending segments, while an identical Nitinol ring terminates the second bending segment. The custom multi-lumen Pebax tubes were fabricated using the procedure described in our previous work~\cite{zhou2025dexterousintramyocardialneedleablation}.

Four Nitinol tendons, each with an OD of 0.5~mm, are routed through the four satellite lumens. Two tendons are laser welded to the intermediate Nitinol ring and form an antagonistic pair for actuating the first bending segment. The other two tendons pass through the intermediate ring and extend along the second bending segment, where they are laser welded to the distal Nitinol ring to actuate the second bending segment. The two tendon pairs are arranged to actuate the bending segments in orthogonal planes. Consequently, although each segment individually undergoes planar bending, their serial combination enables the continuum suction arm to achieve 3D configurations. Together with axial rotation and linear insertion provided by the actuation unit, the proposed CSR has 4 DoFs.

\subsection{Actuation Unit Design}

The prototype of the actuation unit is shown in Fig.~\ref{fig:hardware}(b). To enable bidirectional bending of each continuum segment, two antagonistic tendon actuation mechanisms are employed. 
Each mechanism consists of a bidirectional lead screw driven by a rotary actuator (XM430-W210-R, ROBOTIS, South Korea). 
The free end of each tendon is anchored to a sliding block coupled to a corresponding lead-screw nut. 
The lead screw incorporates left-hand and right-hand threads such that its rotation drives the two sliding bricks symmetrically in opposite directions. 
The two lead-screw mechanisms independently actuate the two bending segments.
The tendon actuation assembly is mounted on a linear stage that provides axial rotation and insertion of the entire continuum suction arm. 
Two additional XM430-W210-R actuators independently drive these motions. 
As shown in Fig.~\ref{fig:hardware}(b), axial rotation is transmitted through a gear pair with an $8{:}5$ ratio, providing torque amplification while rotating the complete tendon actuation assembly together with the continuum arm. 
Linear insertion and retraction are generated by the remaining actuator through a ball-screw mechanism integrated into the linear stage. 
Together, the two tendon-driven bending motions, axial rotation, and linear translation provide four independently actuated DoFs for positioning the suction arm tip.

\section{Method}

\begin{figure*}
    \centering
    \includegraphics[width=\linewidth]{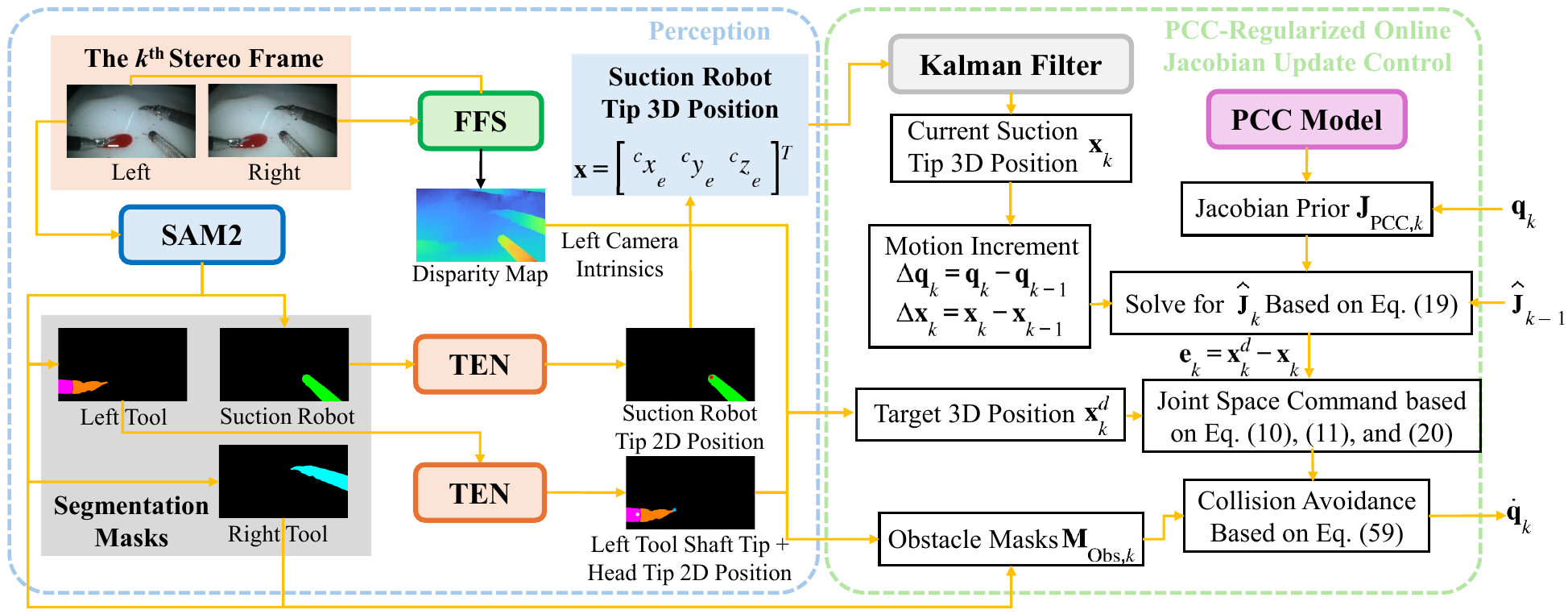}
    \caption{Overview of the proposed autonomous tool-following robotic suction framework.}
    \label{fig:framework}
\end{figure*}

The proposed robotic suction framework supports two operating modes: manual joystick control and autonomous tool-following control. The two modes are included because surgical suction requires both precise surgeon authority and repetitive target-following assistance. In some situations, such as initialization, unexpected tool motion, or safety-critical intervention, the surgeon or the bedside assistant should directly control the suction robot. In other situations, the suction robot should continuously follow the active surgical tool to maintain suction near the operative site and reduce manual workload. In the manual mode, the surgeon can use an Xbox controller to command the suction robot in joint space. This mode provides direct joint-level control of the suction robot and can be used at any time to manually position the robot or override autonomous behavior. In the autonomous tool-following mode, the framework aims to reduce the need for continuous manual positioning of the suction instrument by leveraging the surgeon-controlled left surgical tool as an implicit spatial reference for suction assistance. Rather than explicitly recognizing surgical intent or detecting bleeding events, the framework assumes that the surgical tool provides a task-relevant reference for the desired suction location. Under this assumption, the CSR autonomously tracks the left surgical tool and adjusts its tip position to maintain proximity to the operative region. As shown in Fig.~\ref{fig:framework}, the perception module estimates the 3D positions of the CSR tip and the target associated with the left surgical tool. A visual-servoing controller subsequently computes motor commands to regulate the CSR tip toward the estimated target.

It should be noted that the autonomy of the proposed framework is focused on CSR positioning rather than the complete suction workflow. Specifically, the framework does not autonomously determine when suction is required based on bleeding detection or surgical scene understanding. Instead, the need for suction is determined by the surgical operator, while the framework autonomously maintains the CSR tip near the selected surgical tool during tool-following operation. Since manual joystick control provides direct joint-space teleoperation, the remainder of this section focuses on the autonomous tool-following mode.

\subsection{Perception}

The dVRK stereo endoscope provides synchronized left and right image streams, which are first rectified using the calibrated stereo parameters. Segment Anything Model 2 (SAM2) \cite{ravi2025sam} is then used to extract and track the CSR, the left surgical tool (shaft and head separately), and the right tool (as a whole) from the left image. The disparity map $\mathbf{d}$ is estimated from the rectified stereo pair using Fast-FoundationStereo (FFS)~\cite{wen2026fast}.

\subsubsection{2D Tip Estimation Network (TEN)}

We first estimate the 2D position of the CSR tip from its segmentation mask using a lightweight heatmap-based 2D tip estimation network (TEN). The network receives only the binary CSR mask rather than the RGB image. This makes the estimator less sensitive to illumination, tissue appearance, and color variation. 

\paragraph{Network Architecture} 
TEN localizes the CSR tip directly from its segmentation mask using a U-Net-style encoder--decoder backbone~\cite{ronneberger2015u}. The CSR mask is first cropped around its bounding box and resized to $256\times256$, yielding the network input $\mathbf{M}_c \in \mathbb{R}^{1\times256\times256}$.
The encoder extracts multi-scale features through convolutional blocks and max-pooling, while the decoder progressively restores the spatial resolution using bilinear upsampling and skip connections. Four encoder--decoder stages with channel dimensions of $32$, $64$, $128$, and $256$ are used, together with a $512$-channel bottleneck. Each convolutional block contains two consecutive $3\times3$ convolutions, each followed by batch normalization and a ReLU activation. The U-Net backbone produces a full-resolution feature map $\mathbf{F}
=
f_{\mathrm{UNet}}(\mathbf{M}_c)$, where $\mathbf{F}\in\mathbb{R}^{32\times256\times256}$.
A $1\times1$ convolution then maps the extracted features to a single-channel tip heatmap $\mathbf{L}
=
\operatorname{Conv}_{1\times1}(\mathbf{F})$, where $\mathbf{L}\in\mathbb{R}^{256\times256}$, and $L_{i,j}$ denotes the logit associated with pixel $(i,j)$ at the CSR tip location. 

Unlike a conventional U-Net used for segmentation, which predicts pixel-wise class probabilities, TEN formulates tip estimation as a single-keypoint localization problem. Since each cropped CSR mask contains a single tip, all spatial locations are treated as competing candidates for the tip position. A 2D spatial softmax is therefore applied over the entire heatmap,
\begin{equation}
P(i,j)
=
\frac{
\exp(L_{i,j})
}{
\displaystyle
\sum_{m=1}^{256}
\sum_{n=1}^{256}
\exp(L_{m,n})
},
\end{equation}
where the resulting heatmap satisfies $\sum_{i=1}^{256}
\sum_{j=1}^{256}
P(i,j)
=
1$.
Thus, $\mathbf{P}$ represents a spatial probability distribution over all possible tip locations. 
The CSR tip location is then obtained from the maximum of the spatial probability distribution $(\hat{v}_c,\hat{u}_c)
=
\underset{(i,j)}{\arg\max}\;P(i,j)$.
Finally, $(\hat{u}_c,\hat{v}_c)$ is transformed from the normalized mask crop back to the rectified image coordinate system using the inverse transformation.

\paragraph{Dataset Generation}

TEN is trained using synthetic binary masks of bent tubes with known tip locations. To generate these masks, a tube centerline is first constructed as a smooth planar curve with randomly sampled bending parameters, producing different tube configurations. The centerline is then rasterized into a binary mask by assigning a finite tube width, with the endpoint of the centerline designated as the ground-truth tip location. The generated masks are randomly rotated, flipped, and translated to simulate different tube orientations and positions within the image. Additional augmentations, including random mask dropout and boundary perturbations, are applied to simulate segmentation imperfections. The ground-truth tip coordinates are transformed consistently with each geometric augmentation.
Using this procedure, we generated 100,000 synthetic mask–tip pairs, each consisting of a $256\times256$ binary mask and its corresponding 2D ground-truth tip coordinate. The dataset was split into training and validation sets at a 9:1 ratio.

\paragraph{Training of TEN}

For a ground-truth tip location $(u_{\mathrm{gt}},v_{\mathrm{gt}})$, a Gaussian heatmap is generated as,
\begin{equation}
    G(i,j)
    =
    \exp
    \left[
        -\frac{1}{2}
        \left(
        \frac{i-v_{\mathrm{gt}}}{\sigma}
        \right)^2
        -
        \frac{1}{2}
        \left(
        \frac{j-u_{\mathrm{gt}}}{\sigma}
        \right)^2
    \right],
\end{equation}
where the heatmap standard deviation $\sigma$ is set to 2.0 in this work. The Gaussian target is then normalized over the crop,
\begin{equation}
    \tilde{G}(i,j)
    =
    \frac{G(i,j)}
    {\displaystyle
    \sum_{m=1}^{256}
    \sum_{n=1}^{256}G(m,n)}.
\end{equation}
The primary training objective is the heatmap negative log-likelihood loss. Let $\log P(i,j)$ denote the log-softmax output of the network. The heatmap loss is
\begin{equation}
    \mathcal{L}_{\mathrm{HM}}
    =
    -
    \sum_{i=1}^{256}
    \sum_{j=1}^{256}
    \tilde{G}(i,j)
    \log P(i,j).
\end{equation}
To directly improve localization accuracy, a differentiable coordinate loss is also used. The predicted subpixel coordinate is obtained using the spatial soft-argmax $\hat{u}_c
    =
    \sum_{i=1}^{256}
    \sum_{j=1}^{256}
    jP(i,j)$ and $\hat{v}_c
    =
    \sum_{i=1}^{256}
    \sum_{j=1}^{256}
    iP(i,j)$.
The predicted and ground-truth coordinates are normalized by the crop dimensions minus 1:
\begin{equation}
    \bar{\mathbf{p}}_c
    =
    \frac{1}{255}\begin{bmatrix}
    \hat{u}_c &
    \hat{v}_c
    \end{bmatrix}^T, \qquad
    \bar{\mathbf{p}}_{\mathrm{gt}}
    =
    \frac{1}{255}\begin{bmatrix}
    u_{\mathrm{gt}} &
    v_{\mathrm{gt}}
    \end{bmatrix}^T.
\end{equation}
The coordinate loss $\mathcal{L}_{\mathrm{coord}}$ is a Smooth-$L_1$ loss, and the complete training objective is then,
\begin{equation}
    \mathcal{L}
    =
    \mathcal{L}_{\mathrm{HM}}
    +
    \lambda_{\mathrm{coord}}
    \mathcal{L}_{\mathrm{coord}},
\end{equation}
where the coordinate-loss weight in this work is $\lambda_{\mathrm{coord}}=2.0$.
The network is trained using AdamW for 100 epochs, with a learning rate of $10^{-5}$ and a batch size of 64. 

\subsubsection{CSR 3D Tip Position Estimation}\label{3D_tracking}

To realize closed-loop control of the CSR tip position, we need real-time feedback of its 3D tip position rather than only 2D locations. The tip of the CSR is first localized in the rectified left image using TEN applied to the segmented CSR mask. Let the estimated 2D CSR tip position be $\hat{\mathbf{p}}_{\text{CSR}}
    =
    \begin{bmatrix}
    \hat{u}_{\text{CSR}} & \hat{v}_{\text{CSR}}
    \end{bmatrix}^T$.
The corresponding CSR tip depth is estimated from the stereo disparity map. Since the disparity at a single pixel can be noisy, the depth is computed from valid disparity values inside the CSR mask near the estimated tip. In practice, the smallest valid disparity values within the local CSR region are selected, because they correspond to the largest visible depth on the CSR surface. A median operation is then applied to reduce the influence of disparity outliers. Using the robust disparity estimate $\hat{d}_{\text{CSR}}$, the CSR 3D tip position in the left camera frame $\{c\}$ is obtained by stereo back-projection:
\begin{equation}\label{eq:reconstruct_z}
    {^c z}_{\text{CSR}}
    =
    \frac{f_x B}{\hat{d}_{\text{CSR}}},
\end{equation}
\begin{equation}\label{eq:reconstruct_xy}
    {^c x}_{\text{CSR}}
    =
    \frac{(\hat{u}_{\text{CSR}}-c_x){^c z}_{\text{CSR}}}{f_x},
    \qquad
    {^c y}_{\text{CSR}}
    =
    \frac{(\hat{v}_{\text{CSR}}-c_y){^c z}_{\text{CSR}}}{f_y}.
\end{equation}
where $f_x$, $f_y$, $c_x$, and $c_y$ are the intrinsic parameters of the rectified left camera, and $B$ is the stereo baseline. The controlled CSR 3D tip feature is therefore
$
    \mathbf{x}_{\text{CSR}}
    =
    \begin{bmatrix}
    {^c x}_{\text{CSR}} &
    {^c y}_{\text{CSR}} &
    {^c z}_{\text{CSR}}
    \end{bmatrix}^T
$.
To suppress frame-to-frame fluctuations and occasional abrupt changes in
the estimated CSR tip 3D position, a constant-velocity Kalman filter was applied to the
estimated $\mathbf{x}_{\text{CSR}}$ before it was used as
feedback for closed-loop control. 

\subsubsection{3D Target Estimation from the Left Surgical Tool}

The left surgical tool is segmented into a shaft mask and a head mask. Because the straight cylindrical shaft can be treated as a continuum robot without bending, the 2D shaft end can also be estimated using TEN from its segmentation mask. Let the estimated shaft-tip 2D position be $\hat{\mathbf{p}}_{s}
=
\begin{bmatrix}
\hat{u}_{s} & \hat{v}_{s}
\end{bmatrix}^T$,
and let $\Omega_h$ be the set of pixels inside the segmented tool-head mask. The tool-head tip pixel is selected as the farthest point in the head mask from the estimated shaft end 
$\hat{\mathbf{p}}_{h}
=
\arg\max_{\mathbf{p}\in\Omega_h}
\left\|
\mathbf{p}-\hat{\mathbf{p}}_{s}
\right\|_2$.
This choice provides a point near the distal end of the tool head without requiring an additional tool-head keypoint detector.

The depths of the shaft end and tool-head tip are estimated from valid disparity values in their local neighborhoods within the corresponding segmentation masks. 
Applying the same reconstruction as in (\ref{eq:reconstruct_z}) and (\ref{eq:reconstruct_xy}) to $\hat{\mathbf{p}}_s$ and $\hat{\mathbf{p}}_h$ gives the 3D shaft-tip and tool-head-tip positions, denoted by ${^c\mathbf{x}}_s$ and ${^c\mathbf{x}}_h$, respectively.
The direction from the shaft end toward the distal end of the tool head is then defined as $\mathbf{e}_{\mathrm{tool}}
=
\frac{{^c\mathbf{x}}_h-{^c\mathbf{x}}_s}
{\left\|{^c\mathbf{x}}_h-{^c\mathbf{x}}_s\right\|_2}$.
Rather than directly using the tool-head tip as the target, the desired target is placed at a fixed offset $d_{\mathrm{off}}$ beyond the tool-head tip along the tool direction, which can be written as $\mathbf{x}^{d}
=
{^c\mathbf{x}}_h
+
d_{\mathrm{off}}\mathbf{e}_{\mathrm{tool}}$.
In this work, we empirically set $d_{\mathrm{off}}=5$ mm. The offset is introduced so that the CSR follows the left surgical tool while maintaining a predefined separation from the tool head. This prevents the CSR tip from directly approaching or contacting the surgical instrument while keeping the suction target close to the operative region.

\subsection{Closed-Loop Control}

In RAMIS, the dominant-hand tool (usually the right tool) is commonly used for primary surgical tasks, such as dissection and cauterization, while the nondominant-hand tool assists with tissue grasping, manipulation, and retraction~\cite{petros2010computer}. Accordingly, the left surgical tool was selected as the reference for autonomous tool following, with the objective of regulating the CSR tip toward a target estimated from the left tool's pointing direction.
All visual features are expressed in the left camera frame $\{c\}$. Let the measured CSR 3D tip position and desired target 3D position at control step $k$ be denoted by $\mathbf{x}_k$ and $\mathbf{x}^{d}_k$, respectively. The task-space error is defined as $\mathbf{e}_k
    =
    \mathbf{x}^{d}_k-\mathbf{x}_k
    \in \mathbb{R}^{3}$.
The four-dimensional robot joint command is $\dot{\mathbf{q}}_k
    =
    \begin{bmatrix}
        \dot{D}_k &
        \dot{\phi}_k &
        \dot{\theta}_{1,k} &
        \dot{\theta}_{2,k}
    \end{bmatrix}^{T}
    \in \mathbb{R}^{4}$,
where $D$ is the insertion displacement, $\phi$ is the axial rotation, and $\theta_1$ and $\theta_2$ are the tendon-pair actuations associated with the two bending segments. The local differential relationship between the motor velocities and the CSR-tip velocity is approximated by the Jacobian,
\begin{equation}
    \dot{\mathbf{x}}_k
    = \mathbf{v}_k=
    \mathbf{J}_k\dot{\mathbf{q}}_k,
    \qquad
    \mathbf{J}_k\in\mathbb{R}^{3\times4}.
\end{equation}
Because the robot has four DoFs while the task only contains three Cartesian position variables, the system is kinematically redundant.
The desired task-space velocity of the CSR tip is generated from the position error using a proportional regulation law. Similar to an attractive potential field, the commanded velocity is directed toward the target, while its magnitude is saturated to prevent excessively large commands,
\begin{equation}
    \mathbf{v}^{\mathrm{att}}_k
    =
    \frac{\mathbf{e}_k}
    {\max\left(\|\mathbf{e}_k\|_2,\epsilon\right)}
    \min\left(\alpha\|\mathbf{e}_k\|_2,v_{\max}\right),
\end{equation}
where $\alpha$ is the attraction gain, $v_{\max}$ is the maximum task-space velocity magnitude, and $\epsilon$ is a small positive constant used for numerical stability. In practice, the target 3D position can change between two consecutive control updates because the left tool may be moving continuously. A target-velocity feedforward term is therefore estimated as $\mathbf{v}^{d}_k
    =
    \frac{
        \mathbf{x}^{d}_k-\mathbf{x}^{d}_{k-1}
    }{
        \Delta t
    }$,
where $\Delta t$ is the control period. 
The final desired task-space motion can be written as,
\begin{equation}
    \mathbf{v}_k
    =
    \mathbf{v}^{\mathrm{att}}_k
    +
    \gamma_d\mathbf{v}^{d}_k,
\end{equation}
where $\gamma_d$ is the target-velocity feedforward gain. For fixed target reaching when the left tool is not moving, $\mathbf{v}^{d}_k=\mathbf{0}$.

\subsubsection{PCC-Based Nominal Jacobian}

A piecewise constant curvature (PCC) model \cite{webster2010design} is used as a weak physical prior for the CSR. The forward kinematics can be written as,
\begin{equation}
    \mathbf{T}
    =
    {^c\mathbf{T}_a}
    {^a\mathbf{T}_b}
    {^b\mathbf{T}_e}
    =
    {^c\mathbf{T}_a}
    \begin{bmatrix}
        \cos\phi & -\sin\phi & 0 & 0 \\
        \sin\phi &  \cos\phi & 0 & 0 \\
        0        &  0        & 1 & D \\
        0        &  0        & 0 & 1
    \end{bmatrix}
    {^b\mathbf{T}_e},
\end{equation}
where ${^c\mathbf{T}_a}$ is the transformation from the CSR actuation unit frame $\{a\}$ to the left camera frame $\{c\}$, ${^a\mathbf{T}_b}$ is the transformation from the continuum arm base frame $\{b\}$ to frame $\{a\}$, which contains insertion and axial rotation, and ${^b\mathbf{T}_e}$ is the transformation from the CSR tip frame $\{e\}$ to frame $\{b\}$ from the PCC shape model of the continuum arm.
Suppose the PCC model \cite{webster2010design} gives ${^b\mathbf{T}_e}
    =
    f_{\mathrm{PCC}}(\theta_1,\theta_2)$,
and the corresponding nominal PCC Jacobian is,
\begin{equation}
    \mathbf{J}_{\mathrm{PCC},k}
    =
    \frac{\partial \mathbf{x}}{\partial \mathbf{q}}
    \bigg|_{\mathbf{q}=\mathbf{q}_k}.
\end{equation}
In implementation, this Jacobian is evaluated numerically by finite differences around the current actuation state.

\subsubsection{Coarse Calibration of ${^c\mathbf{T}_a}$}

To obtain a coarse initialization of the PCC-based Jacobian, a short calibration procedure is performed to estimate ${^c\mathbf{T}_a}$. The calibration starts from the predefined home configuration of the CSR, which serves as the reference configuration and is close to, but not required to correspond to, a perfectly straight continuum arm. From this configuration, the insertion motor is moved by a known displacement, $\Delta D=5~\mathrm{mm}$, while the 3D positions of the CSR tip $\mathcal{P}_{D}
    =
    \left\{
    \mathbf{x}_{i}
    \right\}_{i=1}^{N_{D}}$ are recorded using the method described in Section~\ref{3D_tracking},
where ${N_{D}}$ stands for the number of recorded CSR tip positions. A line is fitted to these points using principal component analysis. Let $\bar{\mathbf{x}}_D
    =
    \frac{1}{N_D}
    \sum_{i=1}^{N_D}
    \mathbf{x}_{i}$
be the centroid of the insertion trajectory. The covariance matrix is
\begin{equation}
    \mathbf{\Sigma}_D
    =
    \frac{1}{N_D}
    \sum_{i=1}^{N_D}
    \left(
    \mathbf{x}_{i}
    -
    \bar{\mathbf{x}}_D
    \right)
    \left(
    \mathbf{x}_{i}
    -
    \bar{\mathbf{x}}_D
    \right)^T .
\end{equation}
The insertion direction is estimated as the dominant eigenvector of $\mathbf{\Sigma}_D$:
\begin{equation}
    {^c\mathbf{z}}_a
    =
    \arg\max_{\|\mathbf{v}\|_2=1}
    \mathbf{v}^T \mathbf{\Sigma}_D \mathbf{v},
\end{equation}
and the sign of ${^c\mathbf{z}}_a$ is chosen to be consistent with the measured insertion motion.

A second calibration motion bends the first segment of the CSR while recording the 3D tip trajectory $\mathcal{P}_{B}
    =
    \left\{
    \mathbf{x}_{j}
    \right\}_{j=1}^{N_B}$.
The bending plane is estimated by fitting a plane to $\mathcal{P}_{B}$. Let $\bar{\mathbf{x}}_B
    =
    \frac{1}{N_B}
    \sum_{j=1}^{N_B}
    \mathbf{x}_{j}$
be the centroid of the bending trajectory. The plane normal $\mathbf{n}_B$ is obtained as,
\begin{equation}
    \mathbf{n}_B
    =
    \arg\min_{\|\mathbf{n}\|_2=1}
    \sum_{j=1}^{N_B}
    \left(
    \mathbf{n}^T
    \left(
    \mathbf{x}_{j}
    -
    \bar{\mathbf{x}}_B
    \right)
    \right)^2 .
\end{equation}
The $x$-axis of frame $\{a\}$ is chosen inside the bending plane and orthogonal to the insertion direction:
\begin{equation}
    {^c\mathbf{x}}_a
    =
    \frac{
    \mathbf{n}_B
    \times
    {^c\mathbf{z}}_a
    }{
    \left\|
    \mathbf{n}_B
    \times
    {^c\mathbf{z}}_a
    \right\|_2
    } ,
\end{equation}
and the remaining axis is ${^c\mathbf{y}}_a
    =
    {^c\mathbf{z}}_a
    \times
    {^c\mathbf{x}}_a$.
For convenience, the origin of the actuation frame ${^c\mathbf{o}}_a$ is set at the CSR tip position in the home configuration.
Therefore,
\begin{equation}
    {^c\mathbf{T}_a}
    =
    \begin{bmatrix}
    {^c\mathbf{x}}_a &
    {^c\mathbf{y}}_a &
    {^c\mathbf{z}}_a &
    {^c\mathbf{o}}_a \\
    0 & 0 & 0 & 1
    \end{bmatrix}.
\end{equation}
Note that this calibration is intended only to provide a coarse initialization of the PCC model. Therefore, the home configuration is not assumed to correspond to an ideal zero-curvature configuration. Small deviations from the nominal PCC geometry are tolerated because the resulting PCC Jacobian is used only as a weak physical prior and is subsequently refined based on the method in the following subsection.

\subsubsection{PCC-Regularized Online Jacobian Update}

In practice, the exact Jacobian is difficult to obtain because of tendon coupling, friction, hysteresis, uncertain CSR shape, and segmentation or stereo reconstruction noise. Therefore, the Jacobian is updated online from the measured tip motion.

At control step $k$, the measured actuation displacement and tip displacement are $\Delta\mathbf{q}_k
    =
    \mathbf{q}_k-\mathbf{q}_{k-1}
    $ and $\Delta\mathbf{x}_k
    =
    \mathbf{x}_k-\mathbf{x}_{k-1}$.
Ideally, the updated Jacobian should satisfy $\hat{\mathbf{J}}_k \Delta\mathbf{q}_k
    \approx
    \Delta\mathbf{x}_k$.
A standard Broyden~\cite{jagersand1997experimental} update enforces this measured motion relationship with minimal change to the previous Jacobian estimate. However, when the measured motion is noisy, or the commanded motion excites only part of the actuation space, the Jacobian estimate can drift away from the desired behavior. To reduce this drift, we introduce the nominal PCC Jacobian as a soft model prior. The PCC model provides a nominal Jacobian $\mathbf{J}_{\mathrm{PCC},k}$ at the current actuation state. Instead of replacing the online Jacobian with the PCC model, we use it as a regularizer. The updated Jacobian is obtained by solving,
\begin{equation}\label{eq:pcc_regularization}
\begin{aligned}
    \hat{\mathbf{J}}_{k}
    &=
    \arg\min_{\mathbf{J}}
    \left\|
    \mathbf{J}\Delta\mathbf{q}_k
    -
    \Delta\mathbf{x}_k
    \right\|_2^2  \\
    &\quad+
    \lambda_{\mathrm{prev}}
    \left\|
    \mathbf{J}-\hat{\mathbf{J}}_{k-1}
    \right\|_F^2
    +
    \lambda_{\mathrm{PCC}}
    \left\|
    \mathbf{J}-\mathbf{J}_{\mathrm{PCC},k}
    \right\|_F^2 .
\end{aligned}
\end{equation}
The first term in (\ref{eq:pcc_regularization}) enforces consistency with the observed input-output motion. The second term penalizes large changes from the previous online estimate and improves robustness to noisy measurements. The motor command can then be computed based on the estimated Jacobian $\hat{\mathbf{J}}_k$. The unconstrained damped-least-squares (DLS) solution is
\begin{equation}\label{eq:DLS}
    \dot{\mathbf{q}}^{\mathrm{DLS}}_k
    =
    \hat{\mathbf{J}}_k^{T}
    \left(
        \hat{\mathbf{J}}_k\hat{\mathbf{J}}_k^{T}
        +
        \lambda^2\mathbf{I}
    \right)^{-1}
    \mathbf{v}_k,
\end{equation}
where $\lambda$ is the damping coefficient. 

\subsubsection{Image-Based Surgical Tool Collision Avoidance}

In addition to following the left surgical-tool target, the CSR should avoid collisions with all visible surgical tools. Although 3D collision avoidance can account for the spatial separation between the CSR and tools, it requires reliable depth estimation across the entire tool geometry. In stereo endoscopic images, depth estimation can be challenging due to specular reflections, low-texture tool surfaces, partial occlusions, and computational time, potentially resulting in inaccurate or delayed 3D obstacle reconstruction. In contrast, 2D segmentation provides direct image-space representations of the visible surgical tools without relying on dense depth estimation. Therefore, we adopt a conservative image-based collision avoidance strategy that treats overlapping tool projections as potential collision risks. This approach prioritizes collision prevention while avoiding the additional uncertainty associated with 3D obstacle reconstruction. Specifically, the segmented left tool shaft, head, and the right surgical tool are treated as image-space obstacles. Let $\Omega_{o,k}$ denote the union of obstacle pixels in the rectified left image at time step $k$:
\begin{equation}
    \Omega_{o,k}
    =
    \Omega_{\mathrm{left\ shaft,k}}
    \cup
    \Omega_{\mathrm{left\ head,k}}
    \cup
    \Omega_{\mathrm{right\ tool,k}} .
\end{equation}
Given the estimated CSR tip pixel $\hat{\mathbf{p}}_{\text{CSR},k}$, the closest obstacle pixel is $\mathbf{p}_{o,k}^{*}
    =
    \arg\min_{\mathbf{p}\in\Omega_{o,k}}
    \left\|
    \hat{\mathbf{p}}_{\text{CSR},k}-\mathbf{p}
    \right\|_2$.
The corresponding image-space distance is $\rho_k
    =
    \left\|
    \hat{\mathbf{p}}_{\text{CSR},k}-\mathbf{p}_{o,k}^{*}
    \right\|_2$.
When $\rho_k$ is smaller than a predefined safety distance $\rho_s$, an avoidance constraint is activated. In this work, we set $\rho_s = 300$ pixels. The outward image-space unit direction from the obstacle to the CSR tip is,
\begin{equation}
    \mathbf{n}_{k}
    =
    \frac{
    \hat{\mathbf{p}}_{\text{CSR},k}-\mathbf{p}_{o,k}^{*}
    }{
    \left\|
    \hat{\mathbf{p}}_{\text{CSR},k}-\mathbf{p}_{o,k}^{*}
    \right\|_2+\epsilon
    },
\end{equation}
where $\epsilon$ is a small constant used to avoid division by zero.
The CSR tip image velocity is related to the motor velocity by the image Jacobian,
\begin{equation}
    \dot{\mathbf{p}}_{\text{CSR},k}
    =
    \mathbf{J}_{uv,k}\dot{\mathbf{q}}_k,
\end{equation}
where $\mathbf{J}_{uv,k}$ can be calculated from the previously estimated Jacobian $\hat{\mathbf{J}}_k$,
\begin{equation}
    \mathbf{J}_{uv,k}
    =
    \frac{\partial \mathbf{p}_{\text{CSR},k}}{\partial \mathbf{x}_k}
    \hat{\mathbf{J}}_k.
\end{equation}
From the pinhole camera model in (\ref{eq:reconstruct_z})-(\ref{eq:reconstruct_xy}), we can write,
\begin{equation}
    \frac{\partial \mathbf{p}_{\text{CSR},k}}{\partial \mathbf{x}_k}
    =
    \begin{bmatrix}
    \frac{f_x}{{^cz_{\text{CSR},k}}} & 0 & -\frac{f_x {^cx_{\text{CSR},k}}}{^cz_{\text{CSR},k}^2} \\
    0 & \frac{f_y}{{^cz_{\text{CSR},k}}} & -\frac{f_y {^cy_{\text{CSR},k}}}{^cz_{\text{CSR},k}^2}
    \end{bmatrix}.
\end{equation}
The obstacle distance should not decrease when the CSR tip is near the obstacle,
\begin{equation}
    \mathbf{n}_{k}^{T}
    \dot{\mathbf{p}}_{\text{CSR},k}
    \geq
    \eta(\rho_s-\rho_k),
\end{equation}
where $\eta>0$ controls the strength of the avoidance. Substituting $\dot{\mathbf{p}}_{\text{CSR},k}=\mathbf{J}_{uv,k}\dot{\mathbf{q}}_k$ gives the linear velocity constraint,
\begin{equation}
    \mathbf{a}^{T}\dot{\mathbf{q}}_k
    \geq
    b,
\end{equation}
where,
\begin{equation}
    \mathbf{a}^{T}
    =
    \mathbf{n}_{k}^{T}\mathbf{J}_{uv,k},
    \qquad
    b
    =
    \eta(\rho_s-\rho_k).
\end{equation}
In implementation, the unconstrained following command $\dot{\mathbf{q}}_{0,k}$ is first computed using DLS in (\ref{eq:DLS}). If the avoidance constraint is already satisfied, the command is unchanged. Otherwise, the command is modified as,
\begin{equation}
    \dot{\mathbf{q}}_k
    =
    \dot{\mathbf{q}}_{0,k}
    +
    \frac{
    \max(0,b-\mathbf{a}^{T}\dot{\mathbf{q}}_{0,k})
    }{
    \|\mathbf{a}\|_2^2+\epsilon
    }
    \mathbf{a}.
\end{equation}
This modification lets the CSR tip continue moving toward the left surgical-tool target while preventing image-space motion toward nearby obstacle masks.

\section{Experiments and Results}

The experiments were organized into four stages. First, the accuracy of the proposed CSR 3D tip position estimation method was evaluated against ground-truth measurements. Second, 3D target-reaching experiments were conducted to evaluate the basic closed-loop positioning performance of the CSR. Third, path-following experiments were performed to evaluate moving-target-following performance and compare different Jacobian estimation strategies. Finally, suction experiments were conducted using a bleeding phantom to evaluate the system under static and dynamic surgical-tool motion.

\subsection{Experimental Setup}\label{sec:experimental_setup}

\begin{figure}
    \centering
    \includegraphics[width=\linewidth]{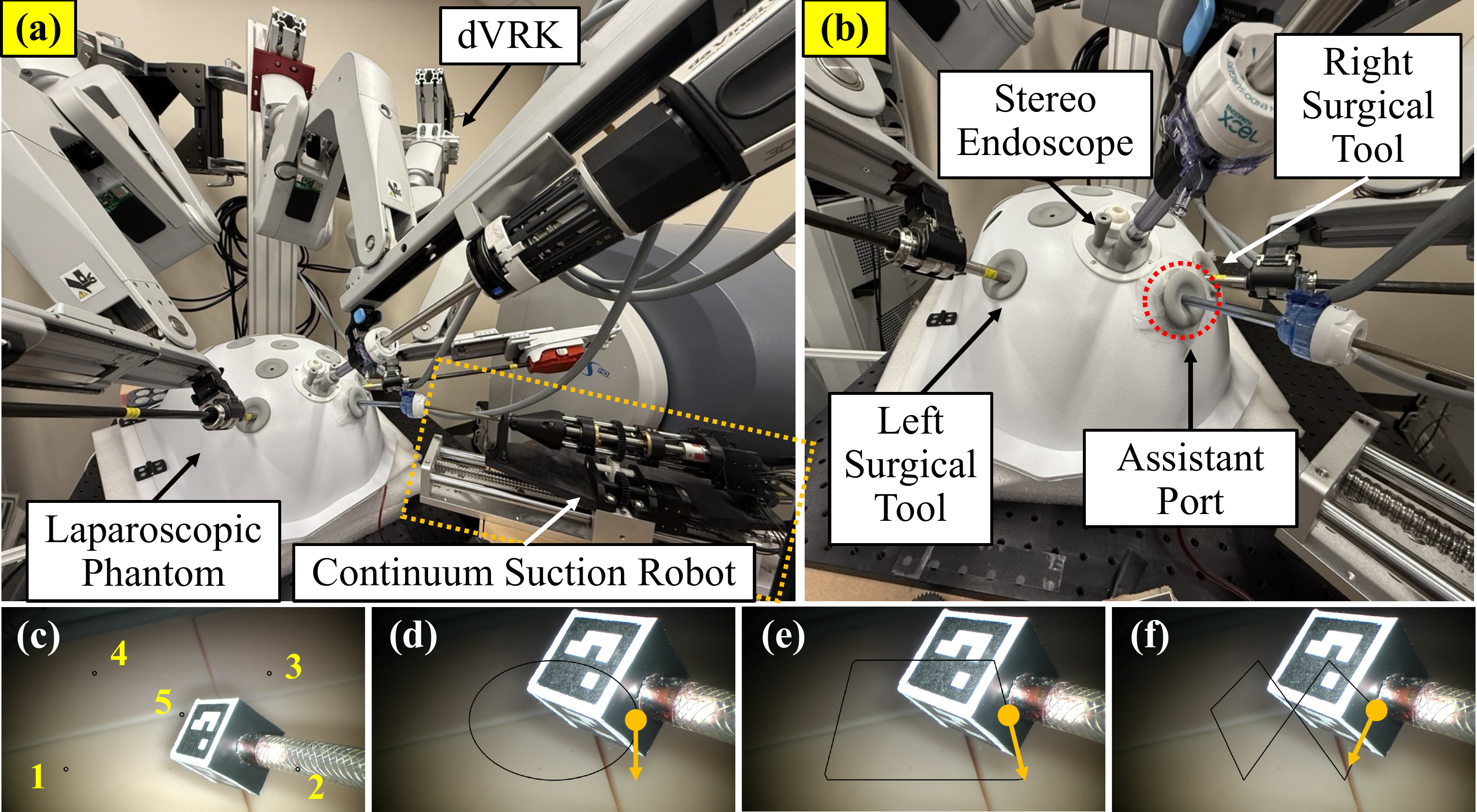}
    \caption{Experimental setup. (a) The proposed CSR, laparoscopic training phantom, and dVRK system. (b) Arrangement of the left and right surgical tools, stereo endoscope, and assistant port used for introducing the CSR. (c) The proposed CSR under the left endoscopic view with the attached AprilTag markers. The five 3D target points for the target-reaching validation are shown. (d)-(f) CSR and the three 3D trajectories (circle, square, and zigzag) for the path-following validation. The orange dot and arrow indicate the starting point and direction of each trajectory.}
    \label{fig:setup}
\end{figure}

The experimental setup is shown in Fig.~\ref{fig:setup}. A dVRK system equipped with a stereo endoscope and two surgical tools was used to simulate the RAMIS environment. The stereo endoscope and surgical tools were introduced into the laparoscopic training phantom through separate trocars. An assistant trocar was placed on the right side of and near the endoscope port in our setup, providing a direct access path to the operative workspace while maintaining separation from the robotic tools.
The proposed CSR was introduced through the assistant port and its tip was positioned within the endoscope field of view.
All perception and control algorithms were executed on a desktop computer
equipped with an NVIDIA GeForce RTX 5090 GPU, an Intel Core Ultra 9
285K CPU, and 128 GB of RAM. TEN was implemented in PyTorch, while
FFS was deployed using ONNX and NVIDIA TensorRT for accelerated stereo disparity estimation. TEN-based tip estimation and FFS disparity estimation were executed concurrently in separate processing threads after SAM2 to reduce the overall latency.

To obtain ground-truth measurements of the CSR tip 3D position, a 3D-printed cubic fiducial marker was attached to the distal end of the CSR without covering the continuum arm for segmentation, as shown in Fig.~\ref{fig:setup}(c)-(f). The cube had a side length of $12~\mathrm{mm}$, with a distinct $10~\mathrm{mm}$ AprilTag~\cite{olson2011apriltag} fiducial marker placed on each of the four side faces. No marker was placed on the distal face of the cube because the CSR is typically oriented down during suction, making this face unlikely to be visible from the endoscope. The four side-facing markers instead provide marker visibility over different axial orientations of the CSR. Since the geometric relationship between each marker face and the cube center was known, the 3D position of the cube center could be calculated from the estimated marker pose using perspective-$n$-point (PnP). The ground-truth CSR 3D tip position was then obtained from the cube center using the known rigid geometric offset of 6 mm between the cube center and the CSR tip. 

\subsection{CSR Tip Tracking Validation}

\begin{figure*}
    \centering
    \includegraphics[width=\linewidth]{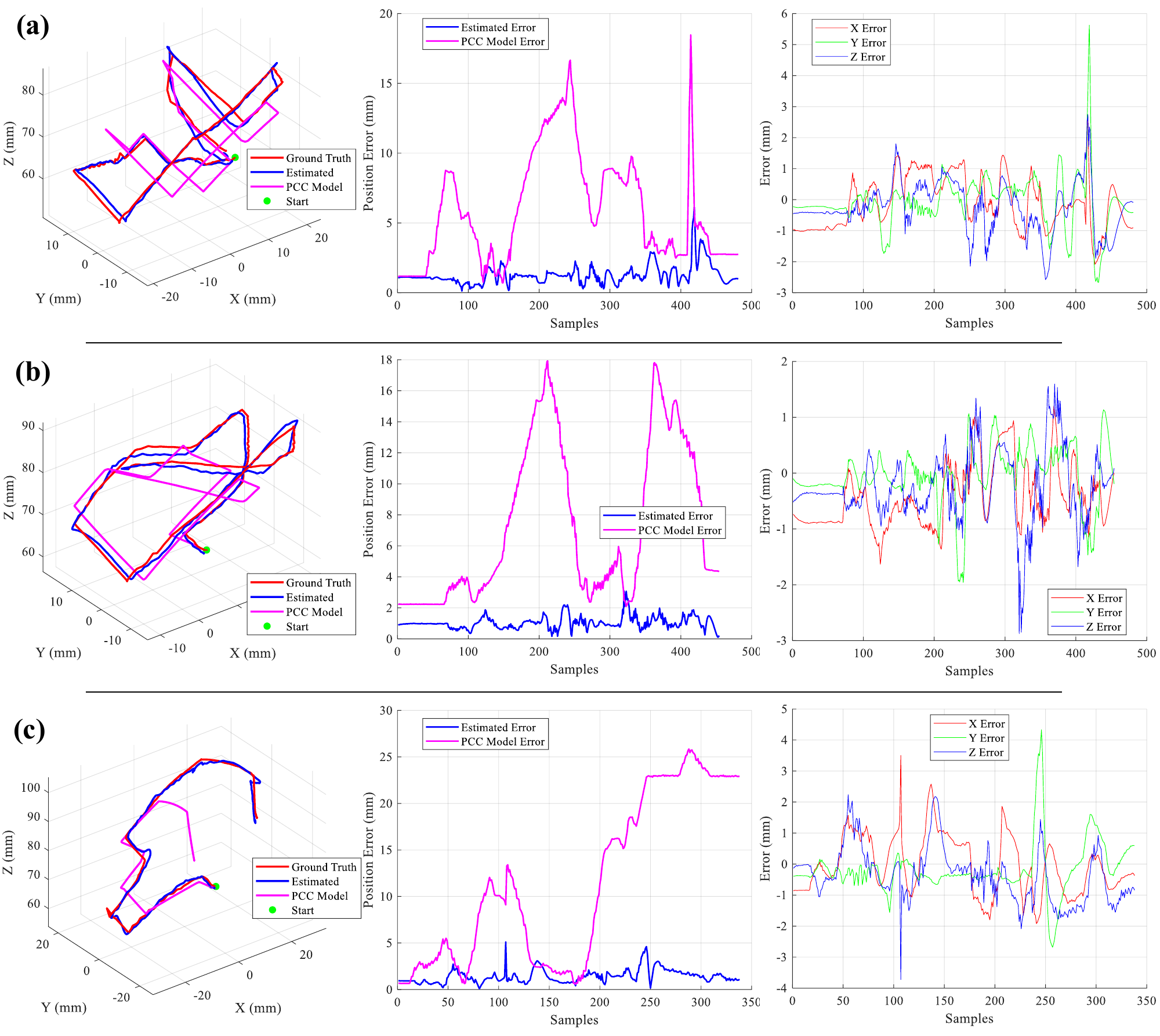}
    \caption{CSR 3D tip tracking validation for three randomly generated trajectories. From left to right: 3D tip trajectories, Euclidean position errors of the proposed vision-based estimation and the PCC model, and estimation errors along the $x$-, $y$-, and $z$-axes of frame $\{c\}$. 
    }
    \label{fig:tracking}
\end{figure*}

The accuracy of the proposed vision-based CSR 3D tip position estimation method was first evaluated. The left and right surgical tools were removed during this experiment. Piecewise-constant random velocity commands were applied to the CSR to generate diverse 3D tip trajectories, with each command maintained for a random duration to ensure continuous motion between updates.
During each trial, the ground-truth 3D tip positions and the ones estimated by the proposed method were continuously recorded. For comparison, the CSR 3D tip position predicted by the PCC model was also computed using the corresponding motor inputs and the calibrated transformation ${^c\mathbf{T}_a}$. Three trials with different trajectories were conducted, as shown in Fig.~\ref{fig:tracking}.

\begin{table*}[t]
\centering
\caption{CSR 3D Tip Tracking Validation Results 
}
\label{tab:tracking_results}
\setlength{\tabcolsep}{5pt}
\begin{tabular}{c c c c c c c c}
\hline
\textbf{Trial} & \textbf{Frames} & \textbf{Method} &
\textbf{Euclidean Error (mm)} & \textbf{RMSE (mm)} &
\textbf{$x$ Error (mm)} & \textbf{$y$ Error (mm)} & \textbf{$z$ Error (mm)} \\
\hline
\multirow{2}{*}{1}
& \multirow{2}{*}{481}
& PCC Model & $5.88 \pm 3.89$ & 7.04
& $3.42 \pm 2.49$ & $2.97 \pm 2.73$ & $3.04 \pm 2.50$ \\
& & Proposed & $1.26 \pm 0.72$ & 1.46
& $0.72 \pm 0.44$ & $0.55 \pm 0.64$ & $0.65 \pm 0.54$ \\
\hline

\multirow{2}{*}{2}
& \multirow{2}{*}{454}
& PCC Model & $7.24 \pm 5.03$ & 8.82
& $5.88 \pm 5.28$ & $2.42 \pm 1.41$ & $2.19 \pm 1.65$ \\
& & Proposed & $1.04 \pm 0.42$ & 1.12
& $0.63 \pm 0.33$ & $0.36 \pm 0.38$ & $0.54 \pm 0.42$ \\
\hline

\multirow{2}{*}{3}
& \multirow{2}{*}{338}
& PCC Model & $11.43 \pm 8.96$ & 14.51
& $9.75 \pm 8.46$ & $2.12 \pm 1.75$ & $4.94 \pm 3.49$ \\
& & Proposed & $1.41 \pm 0.73$ & 1.59
& $0.80 \pm 0.50$ & $0.56 \pm 0.64$ & $0.76 \pm 0.59$ \\
\hline

\multirow{2}{*}{\textbf{Overall}}
& \multirow{2}{*}{\textbf{1273}}
& PCC Model & $7.84 \pm 6.40$ & 10.12
& $5.98 \pm 6.12$ & $2.54 \pm 2.11$ & $3.24 \pm 2.78$ \\
& & \textbf{Proposed} & $\mathbf{1.22 \pm 0.65}$ & \textbf{1.39}
& $\mathbf{0.71 \pm 0.43}$ & $\mathbf{0.48 \pm 0.57}$ & $\mathbf{0.64 \pm 0.52}$ \\
\hline
\end{tabular}
\end{table*}

Across all three trials, a total of 1,273 points were evaluated. The proposed method achieved an overall mean 3D Euclidean error of $1.22 \pm 0.65~\mathrm{mm}$ and an RMSE of $1.39~\mathrm{mm}$. The corresponding mean absolute errors along the $x$-, $y$-, and $z$-axes were $0.71 \pm 0.43$, $0.48 \pm 0.57$, and $0.64 \pm 0.52~\mathrm{mm}$, respectively. Moreover, the mean 3D error remained between $1.04$ and $1.41~\mathrm{mm}$ across the three trajectories, indicating consistent tracking accuracy under different CSR configurations. In comparison, the PCC model resulted in an overall mean 3D error of $7.84 \pm 6.40~\mathrm{mm}$ and an RMSE of $10.12~\mathrm{mm}$. These large discrepancies can arise from unmodeled effects such as fabrication uncertainties, tendon transmission nonlinearities, and deviations from the ideal PCC assumption. These results support the use of vision-based 3D tip estimation as the position feedback for closed-loop control, while the PCC model is retained only as a weak physical prior.

\begin{table}[t]
\centering
\caption{Execution Time of the Perception Pipeline}
\label{tab:execution_time}
\renewcommand{\arraystretch}{1.1}
\setlength{\tabcolsep}{4pt}
\begin{tabular}{l c c}
\hline
\textbf{Processing Step} & \textbf{Input Size} & \textbf{Execution Time (ms)} \\
\hline
SAM2                    & $640 \times 360$ & $17.36 \pm 2.08$ \\
TEN                     & $256 \times 256$ & $3.88 \pm 1.63$ \\
FFS  & $960 \times 540$ & $29.57 \pm 1.97$ \\
Post-processing         & --                & $5.23 \pm 0.78$ \\
\hline
Overall Pipeline        & $1920 \times 1080$                & 52.16 (19.17 Hz) \\
\hline
\end{tabular}
\end{table}

The execution times of the main components are also summarized in
Table~\ref{tab:execution_time}. The input image of size $1920 \times 1080$ was resized for computational efficiency before each module. SAM2 and TEN required
$17.36 \pm 2.08~\mathrm{ms}$ and $3.88 \pm 1.63~\mathrm{ms}$,
respectively, while FFS required
$29.57 \pm 1.97~\mathrm{ms}$. Since FFS was
executed concurrently with TEN,
the execution times of these components do not contribute additively to
the overall latency. Post-processing required an additional
$5.23 \pm 0.78~\mathrm{ms}$. Based on the measured component execution
times, the perception pipeline required approximately $52.16~\mathrm{ms}$
per frame, corresponding to a processing rate of approximately
$19.17~\mathrm{Hz}$. This processing rate is sufficient for the
closed-loop control frequency of $10~\mathrm{Hz}$ used in the previous experiments.

\subsection{CSR Static Target Reaching Validation}

The static target-reaching performance of the proposed CSR was evaluated using five predefined target positions in the left camera frame $\{c\}$, as shown in Fig.~\ref{fig:setup}(c). The targets consisted of four corners and the center of a rectangular region with dimensions of $60 \times 40~\mathrm{mm}$. The center point was defined at a depth of $100~\mathrm{mm}$ from the stereo endoscope. The rectangular target distribution was selected to span a representative portion of the visible CSR workspace in the left endoscopic camera and to evaluate reaching performance at both central and peripheral target locations. 
For each trial, the CSR was commanded to autonomously reach the target from the home configuration. The closed-loop controller was executed at $10~\mathrm{Hz}$. A target was considered reached when the Euclidean distance between the estimated tip position and the desired target position was less than $1~\mathrm{mm}$ for three consecutive cycles. A maximum reaching time of $30~\mathrm{s}$ was imposed, and a trial was considered unsuccessful if this condition was not satisfied within the time limit. Upon successful convergence, the ground-truth CSR 3D tip position was obtained using the marker described in Section~\ref{sec:experimental_setup}. The final reaching error was calculated as the Euclidean distance between the desired target position and the ground-truth tip position. The time required to satisfy the reaching condition was also recorded. Each of the five target positions was repeated five times.
For comparison, the proposed controller was evaluated against two online adaptation baselines: the classical Broyden update~\cite{jagersand1997experimental} and a residual Jacobian update~\cite{zhai2025model}. Broyden's method represents a model-free approach that directly updates the complete Jacobian from measured changes in motor commands and task-space motion without relying on a kinematic model. In contrast, the residual method retains the nominal model-based Jacobian and estimates an additive correction based on the discrepancy between the measured and model-predicted tip motions. These two baselines represent complete model-free Jacobian adaptation and model-based residual compensation, respectively.

\begin{table}[t]
\centering
\caption{CSR Static 3D Target-Reaching Results}
\label{tab:target_reaching}
\setlength{\tabcolsep}{3pt}
\begin{tabular}{c c c c c}
\hline
\textbf{Method} & \textbf{Target} &
\textbf{Time (s)} &
\textbf{Error (mm)} &
\textbf{Success (\%)} \\
\hline

\multirow{6}{*}{Proposed}
& 1 & 14.96 & 0.82 & 100 \\
& 2 & 10.36 & 1.84 & 100 \\
& 3 & 18.44 & 1.36 & 100 \\
& 4 & 15.40 & 0.72 & 100 \\
& 5 & 11.78 & 1.28 & 100 \\
& Average & $\mathbf{14.19}$ & $\mathbf{1.20}$ & $\mathbf{100}$ \\
\hline

\multirow{6}{*}{Broyden~\cite{jagersand1997experimental}}
& 1 & 17.28 & 1.48 & 100 \\
& 2 & 11.64 & 1.82 & 100 \\
& 3 & 23.52 & 1.24 & 80 \\
& 4 & 15.68 & 2.40 & 100 \\
& 5 & 12.56 & 1.46 & 100 \\
& Average & 16.14 & 1.68 & 96 \\
\hline

\multirow{6}{*}{Residual~\cite{zhai2025model}}
& 1 & 15.78 & 1.62 & 100 \\
& 2 & 8.52 & 0.94 & 100 \\
& 3 & 19.92 & 1.32 & 100 \\
& 4 & 22.24 & 0.80 & 80 \\
& 5 & 17.66 & 1.76 & 100 \\
& Average & 16.82 & 1.29 & 96 \\
\hline
\end{tabular}%
\end{table}

The target-reaching results are summarized in Table~\ref{tab:target_reaching}. The proposed method successfully reached all five targets, achieving a 100\% success rate with an overall final positioning error of $1.20~\mathrm{mm}$. The average target reaching time was $14.19~\mathrm{s}$. In comparison, Broyden's method achieved an overall error of $1.68~\mathrm{mm}$ and a 96\% success rate, with an average target reaching time of $16.14~\mathrm{s}$. The residual Jacobian compensation method achieved an overall error of $1.29~\mathrm{mm}$ and a 96\% success rate, with an average target reaching time of $16.82~\mathrm{s}$. Note that the success criterion was evaluated using the vision-estimated tip position, whereas the reported reaching errors were calculated using the fiducial-based ground-truth position.
The proposed method therefore maintained low positioning errors across all five target locations while completing the target-reaching task in less time. The improved success rate and shorter reaching time suggest that the weak PCC regularization provides a useful model prior for online Jacobian estimation without compromising its adaptability.

\subsection{CSR Path Following Validation}

\begin{figure*}
    \centering
    \includegraphics[width=\linewidth]{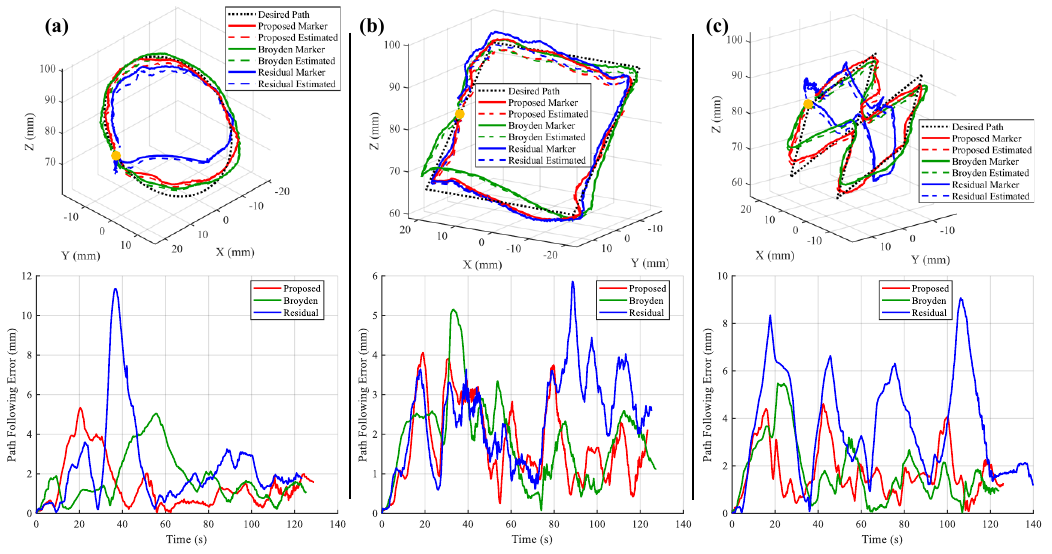}
    \caption{Closed-loop path-following performance of the three control methods along (a) circular, (b) square, and (c) zigzag trajectories. The desired path is shown as a black dotted line. Solid lines represent the CSR 3D tip positions measured using the AprilTag marker, while dashed lines represent the tip positions estimated during closed-loop control. Red, green, and blue denote the proposed, Broyden, and residual methods, respectively. The bottom row shows the corresponding path-following errors, calculated as the shortest 3D distance between the AprilTag-measured tip position and the desired path. The orange dot indicates the starting point of each trajectory.}
    \label{fig:path_following}
\end{figure*}

The path-following performance of the proposed CSR was evaluated using three representative trajectories: a circle, a square,
and a zigzag path, as shown in Fig.~\ref{fig:setup}d-f. The circle
was selected to evaluate tracking under smooth and continuously varying
motion, whereas the square introduces abrupt changes in motion direction
at its corners. The zigzag trajectory further evaluates repeated
alternating changes in motion direction. To evaluate 3D motion rather
than motion confined to a plane parallel to the image plane, all three
trajectories were tilted by $45^{\circ}$ with respect to their original
planar configurations. All trajectories were defined analytically,
allowing the desired 3D target position and velocity to be directly
derived as functions of time.
For each trajectory, the CSR was initialized at the predefined home
configuration and first moved to the starting point of the desired path.
The same two existing Jacobian estimation methods evaluated in the
target-reaching experiment were
also evaluated. The closed-loop controller was also executed at
$10~\mathrm{Hz}$.

\begin{table}[t]
\centering
\caption{Closed-loop path-following and tip-position estimation performance for the three trajectories.}
\label{tab:path_following}
\begin{tabular}{llcccc}
\hline
\textbf{Shape} &
\textbf{Method} &
\multicolumn{2}{c}{\textbf{Following Err (mm)}} &
\multicolumn{2}{c}{\textbf{Estimation Err (mm)}} \\
\cline{3-4} \cline{5-6}
&
&
\textbf{mean $\pm$ std} &
\textbf{RMSE} &
\textbf{mean $\pm$ std} &
\textbf{RMSE} \\
\hline

Circle
& Proposed
& $\mathbf{1.40 \pm 1.23}$ & $\mathbf{1.87}$
& $0.94 \pm 0.50$ & 1.06 \\

& Broyden
& $1.74 \pm 1.23$ & 2.12
& $1.00 \pm 0.72$ & 1.24 \\

& Residual
& $2.40 \pm 2.30$ & 3.31
& $1.10 \pm 0.62$ & 1.26 \\

\hline

Square
& Proposed
& $\mathbf{1.78 \pm 1.00}$ & $\mathbf{2.04}$
& $1.21 \pm 0.71$ & 1.40 \\

& Broyden
& $1.86 \pm 1.07$ & 2.15
& $1.12 \pm 0.64$ & 1.29 \\

& Residual
& $2.40 \pm 1.15$ & 2.66
& $1.27 \pm 0.77$ & 1.48 \\

\hline

Zigzag
& Proposed
& $\mathbf{1.72 \pm 1.06}$ & $\mathbf{2.02}$
& $1.16 \pm 0.44$ & 1.24 \\

& Broyden
& $1.72 \pm 1.27$ & 2.14
& $1.02 \pm 0.46$ & 1.12 \\

& Residual
& $3.54 \pm 2.03$ & 4.08
& $1.54 \pm 0.55$ & 1.64 \\

\hline
\end{tabular}
\end{table}

The quantitative results are summarized in Table~\ref{tab:path_following}. The proposed method achieved the lowest
path-following RMSE for all three trajectories, with RMSEs of $1.87$,
$2.04$, and $2.02~\mathrm{mm}$ for the circle, square, and zigzag
trajectories, respectively. The corresponding mean path-following errors
were $1.40 \pm 1.23$, $1.78 \pm 1.00$, and $1.72 \pm 1.06~\mathrm{mm}$. In comparison, Broyden's method resulted in RMSEs of $2.12$, $2.15$, and $2.14~\mathrm{mm}$, while the residual method resulted in RMSEs of $3.31$, $2.66$, and $4.08~\mathrm{mm}$, respectively. The difference was particularly pronounced for the zigzag trajectory, where the residual method exhibited larger deviations during repeated changes in motion direction. Overall, the proposed method maintained consistent path-following accuracy across all three trajectories. As a supplementary verification of the CSR 3D tracking performance, the mean tip-position estimation errors remained between $0.94$ and $1.54~\mathrm{mm}$ across all trajectories and control methods, with RMSEs ranging from $1.06$ to $1.64~\mathrm{mm}$. These results are consistent with the previous validation and confirm that millimeter-level tip-position feedback was maintained during closed-loop path following.

\subsection{CSR Autonomous Tool-Following Suction Validation}

To further evaluate the proposed CSR as an integrated suction assistant, tool-following suction experiments were conducted using a custom-designed bleeding phantom and the dVRK surgical tools. The experiments evaluated the ability of the CSR to autonomously position its tip relative to the left surgical tool and remove blood-mimicking fluid under both static and dynamic tool motions.

\subsubsection{Bleeding Phantom}

\begin{figure}[t]
    \centering
    \includegraphics[width=\linewidth]{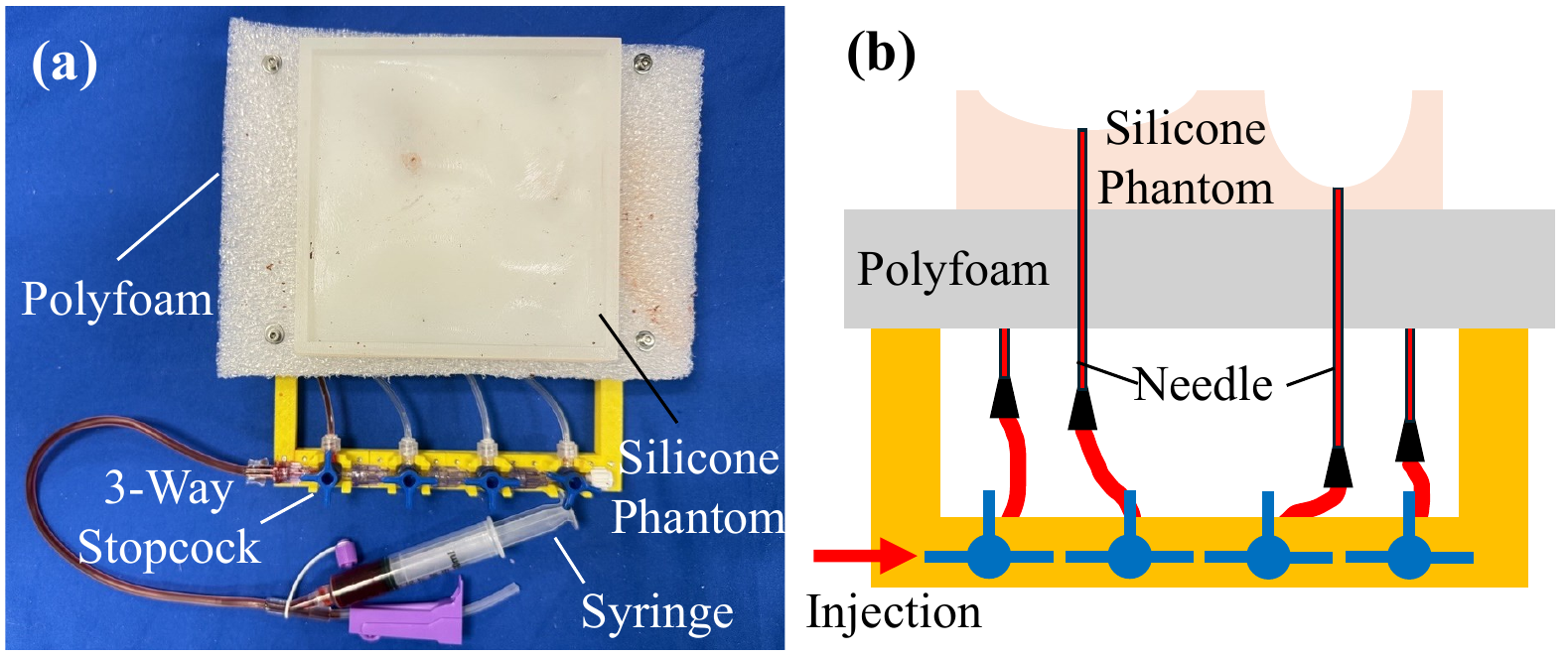}
    \caption{Bleeding phantom used for the autonomous suction experiments.
    (a) Top view of the phantom prototype.
    (b) Cross-sectional schematic illustrating the internal structure and
    fluid injection mechanism.}
    \label{fig:phantom}
\end{figure}

A bleeding phantom was developed, as shown in
Fig.~\ref{fig:phantom}. The phantom consisted of a
$12\times12~\mathrm{cm}$ silicone surface supported by a polyfoam base.
Following~\cite{ou2024autonomous}, the 3D model of the silicone phantom was generated using a randomized B\'ezier surface to provide a nonplanar surgical
workspace.
Four 22-gauge needles were inserted through the polyfoam support into the underside of the silicone phantom and fixed in position by the polyfoam. Four three-way stopcocks were connected in series, and each needle was connected to one of the stopcocks, allowing the fluid supply to each needle to be individually
enabled or disabled. This configuration enabled selection of different bleeding locations as well as simultaneous activation of multiple bleeding sites.
Unlike previously reported suction phantoms, in which blood-mimicking fluid was introduced onto the phantom surface from an external source~\cite{lai2021verticalized,richter2021autonomous,ou2024autonomous}, the proposed phantom delivered the fluid from beneath the silicone surface through the embedded needles, more closely replicating clinical bleeding conditions. Water mixed with red dye was used as the blood-mimicking fluid throughout the experiments.

\subsubsection{Static-Tool-Following Suction Validation}

\begin{figure}[t]
    \centering
    \includegraphics[width=\linewidth]{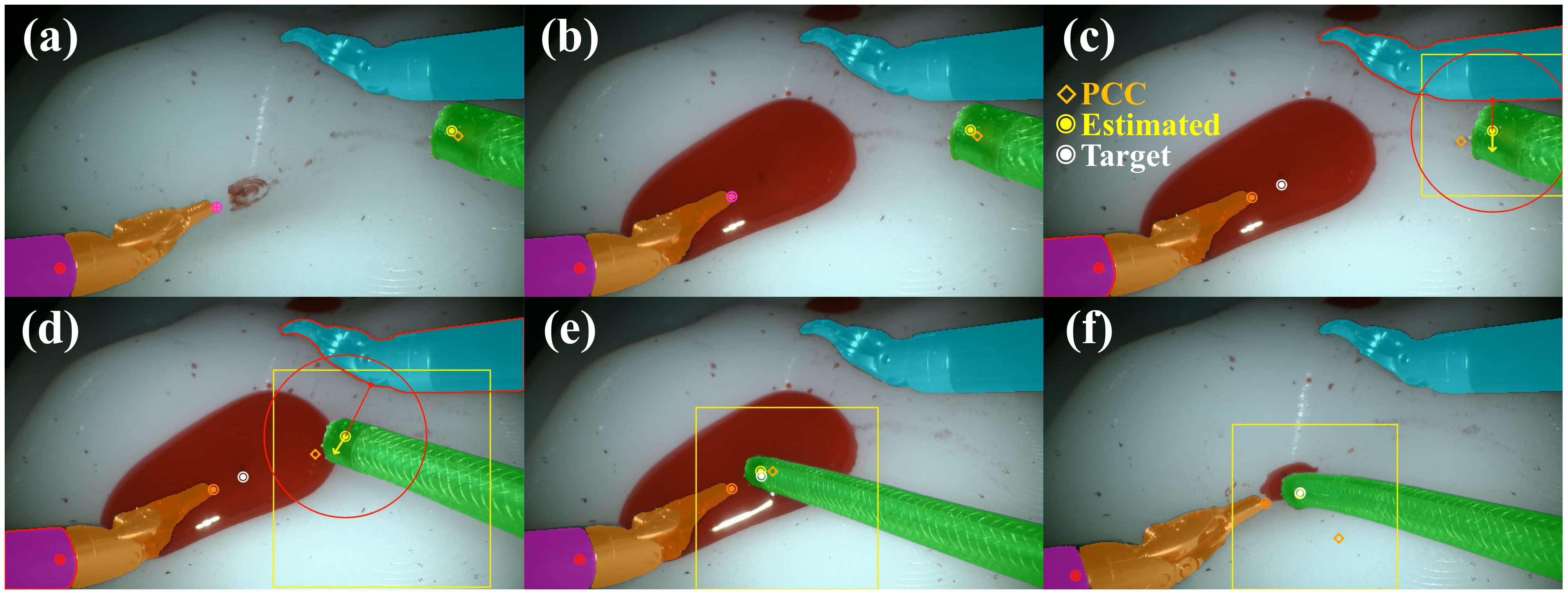}
    \caption{Suction using the CSR while following a static surgical tool. (a) Perception initialization showing segmentation of the CSR (green), left-tool shaft (purple), left-tool head (orange), and right surgical tool (blue). (b) Blood-mimicking fluid emerging from within the phantom. (c) Initiation of autonomous tool following with the estimated CSR tip and target. The red circle denotes the predefined 2D safety region, and the yellow box denotes the cropped CSR mask used as input to TEN. (d) The CSR maintains separation from the right surgical tool while approaching the target. (e) The CSR reaches the target position. (f) Suction of the blood-mimicking fluid.}
    \label{fig:demo_1}
\end{figure}

The autonomous suction performance of the proposed CSR was first
evaluated with stationary surgical instruments, as shown in
Fig.~\ref{fig:demo_1}. During each trial, both the left and right
surgical tools remained stationary. The left surgical tool was used to
define the desired suction target, while both surgical tools were
treated as obstacles. The four bleeding sites of the phantom were
evaluated individually, with five trials performed at each site,
resulting in a total of 20 trials. At the beginning of each trial, blood-mimicking fluid was released from
within the phantom through the selected bleeding site. The CSR was then
commanded to autonomously approach the target estimated from the left
surgical tool, while the collision-avoidance constraint remained active.
The target was considered reached when the Euclidean distance between
the estimated CSR tip position and the estimated target position was
less than $1~\mathrm{mm}$ for three consecutive control cycles. Upon
satisfying this condition, suction was initiated using a Gomco Model 300
tabletop aspirator (Allied Healthcare Products, Inc., USA). After each suction, CSR was commanded to go back to home position.
The volume of blood-mimicking fluid recovered by the suction system was
measured after each trial and used to calculate the fluid removal ratio.
Across the 20 trials, the CSR required an average of $9.3~\mathrm{s}$ to
reach the suction target and achieved an average fluid removal ratio of
$93.5\%$. These results demonstrate the ability of the integrated system
to autonomously localize and reach suction targets defined relative to a
stationary surgical tool and subsequently remove blood-mimicking fluid
from multiple bleeding locations.

\subsubsection{Dynamic-Tool-Following Suction Validation}

\begin{figure}[t]
    \centering
    \includegraphics[width=\linewidth]{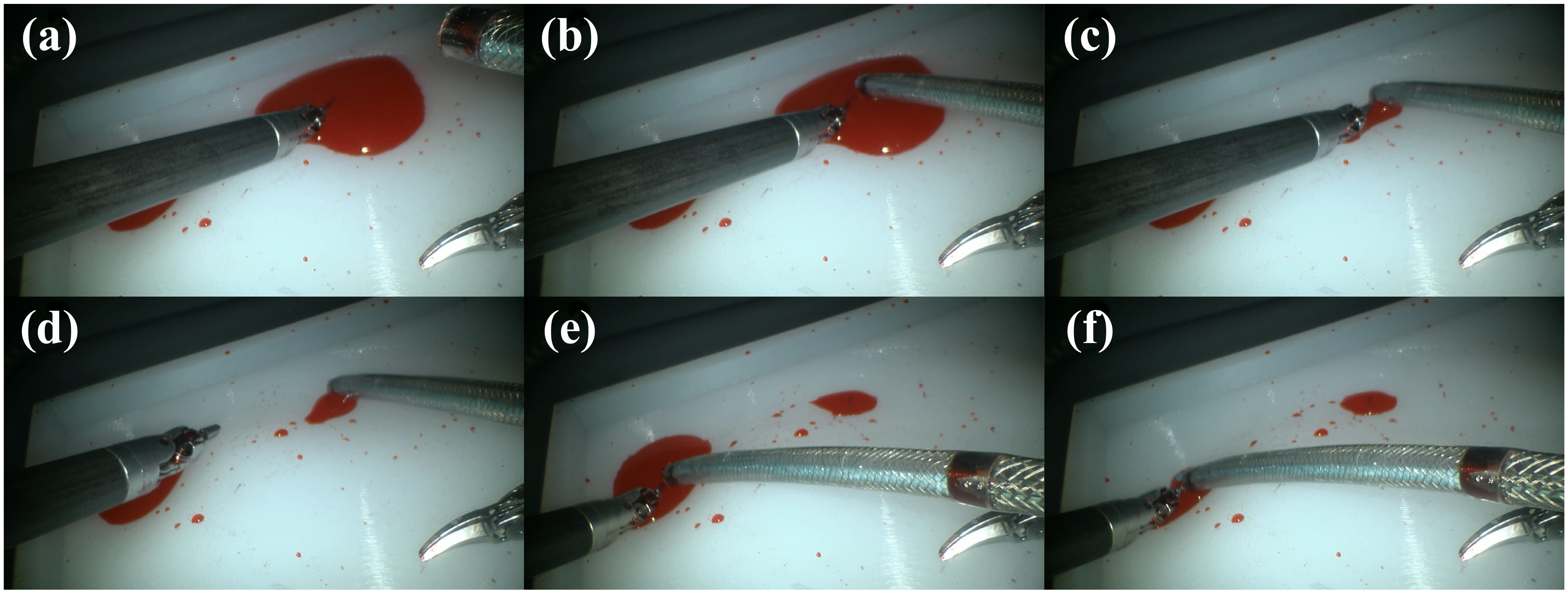}
    \caption{Clean view of suction using the CSR while following a moving surgical tool.
(a) Initial configuration. (b) The CSR autonomously follows the left
surgical tool and reaches the first suction target. (c) Completion of
suction at the first bleeding site. (d) The left surgical tool moves to
a second bleeding site, defining a new suction target. (e) The CSR
autonomously follows the moving surgical tool and reaches the second
target. (f) Completion of suction at the second bleeding site.}
    \label{fig:demo_2}
\end{figure}

The autonomous suction capability of the CSR was further evaluated while
the left surgical tool was moving, as shown in Fig.~\ref{fig:demo_2}. For clarity, the segmentation masks, estimated tip and target positions,
and other perception overlays shown in Fig.~\ref{fig:demo_1} are omitted
from Fig.~\ref{fig:demo_2}.
The suction target was continuously updated from
the estimated pose of the left surgical tool, and the CSR continuously
followed the moving target using the same closed-loop control strategy
employed in the path-following experiments. 
At the beginning of each trial, the left surgical tool was pointing at the first bleeding site, and the CSR autonomously followed the
corresponding target to perform suction. After suction at the first site,
the left surgical tool was moved toward a second bleeding site.
During this motion, the target position was continuously updated, and the
CSR followed the moving surgical tool until the second bleeding site was
reached, where suction was performed again. 
Five trials were conducted. The average times required for the CSR to
reach the first and second suction targets were $9.5~\mathrm{s}$ and
$8.0~\mathrm{s}$, respectively. Again, the fluid removal ratio was calculated by measuring the volume of blood-mimicking fluid before and after suction. The average fluid removal ratio  across
the five trials was $92.7\%$. 
These results demonstrate that the
integrated perception and control framework can continuously update and
follow a target defined by a moving surgical tool while performing
suction at multiple bleeding locations.

\subsection{Future Work}

The experimental results demonstrate the feasibility of the proposed CSR
for vision-guided autonomous tool following and suction. Several
directions can be explored to further improve the system.

\subsubsection{Perception Robustness}

The proposed system relies on the quality of SAM2 segmentation and FFS
disparity estimation. Future work will improve perception robustness under
challenging conditions such as occlusion and specular reflection.

\subsubsection{Better Real-Time Performance}

Improving the computational efficiency of the perception pipeline could
enable higher control frequencies and faster CSR motion.

\subsubsection{Multi-Instrument Motion}

Only the left surgical tool was moved during the dynamic tool-following
experiments. Future experiments will consider simultaneous motion of
multiple surgical instruments.

\subsubsection{Ex Vivo and In Vivo Validation}

The current validation was performed on a benchtop phantom. Future work
will evaluate the system in ex vivo and in vivo settings with more
realistic surgical conditions.

\subsubsection{Extended Tool Functionality}

The current CSR primarily provides suction. Future designs will
incorporate additional functions commonly performed using surgical
suction instruments, such as tissue lifting and retraction, to further
expand its utility during RAMIS. 

\section{Conclusion}

We present a continuum suction robot (CSR) for robot-assisted minimally
invasive surgery (RAMIS) that integrates a continuum robotic platform,
real-time 3D CSR tip position estimation, and closed-loop motion control.
A stereo vision framework was developed for real-time 3D tracking of the
CSR tip. An online Jacobian estimation method incorporating a piecewise
constant curvature (PCC) model as a weak physical prior was developed to
enable autonomous tool following without requiring an accurate kinematic
model. The proposed system was validated through 3D tip position
estimation, target reaching, path following, and benchtop autonomous suction
experiments. The 3D tip position estimation achieved a mean error of
$1.22~\mathrm{mm}$ at approximately $19~\mathrm{Hz}$, while the
closed-loop path-following experiments achieved a mean following error
as low as $1.40~\mathrm{mm}$. A bleeding phantom was also developed to
generate blood-mimicking fluid emerging from within the phantom through
predefined bleeding sites, rather than introducing the fluid externally
onto the phantom surface. Using this phantom, the CSR reached the suction
targets in $10~\mathrm{s}$ on average and achieved
fluid removal ratios of $93.5\%$ and $92.7\%$ for static and dynamic
tool following, respectively. Future work will focus on improving
perception robustness and computational efficiency, evaluating
simultaneous motion of multiple surgical instruments, conducting ex vivo
and in vivo studies, and extending the CSR with additional surgical functions such as tissue lifting and retraction.



\bibliographystyle{IEEEtran}
\bibliography{references}





\end{document}